\documentclass[runningheads]{llncs}

\usepackage[T1]{fontenc}
\usepackage{graphicx}
\usepackage{amsmath}
\usepackage{amssymb}
\usepackage{booktabs}
\usepackage{graphicx}
\usepackage{array}
\usepackage{colortbl}
\usepackage{xcolor}
\usepackage{pgfplots}
\usepgfplotslibrary{groupplots}
\pgfplotsset{compat=1.18}

\newcolumntype{V}{>{\columncolor{gray!10}}c}

\newif\ifanonymous
\anonymousfalse 

\begin{document}
\title{FATES: Training-Free Multi-Scale Evidence Aggregation for Time-Series Anomaly Detection}
\titlerunning{FATES}

\ifanonymous

    \author{Anonymous Author(s)\thanks{Code is available at \url{https://anonymous.4open.science/r/FATES-65BA}.}}
    \authorrunning{Anonymous}
    \institute{Anonymous Institution}

\else

    \author{Zhixin Guo\inst{1,2,3}\and
    Hua Zhu\inst{1,2,3}\thanks{Corresponding author: \texttt{zhuhua925@126.com}} \and
    Qi Shi\inst{1,2,3} \and
    Linqiang Ge\inst{1,2,3} \and
    Bendian Nie\inst{4} \and
    Yuanrui Zhao\inst{1,2,3} \and
    Xiaohan Li\inst{1,2,3}}

    \authorrunning{Z. Guo et al.}

    \institute{
    Shanghai Satellite Network Research Institute Co., LTD., Shanghai, 201210, China \and
    State Key Laboratory of Satellite Network, Shanghai, 201210, China \and
    Shanghai Key Laboratory of Satellite Network, Shanghai, 201210, China \and
    China Satellite Network Innovation Co., LTD., Beijing, 100029, China
    }

\fi

%
\maketitle              

\begin{abstract}
Multivariate time-series anomaly detection (TSAD) is important for monitoring complex systems, where anomalies may involve channel variability, cross-channel dependencies, or local temporal patterns. Training-based methods achieve strong performance but often require per-series optimization. Classical training-free detectors avoid this optimization but trail the strongest learning-based methods. We propose FATES, a training-\textbf{f}ree multi-scale evidence \textbf{a}ggregation method for \textbf{t}im\textbf{e}-\textbf{s}eries anomaly detection. FATES scores windows using three reference-relative statistics, which we call witnesses: marginal variance deviation, the squared norm of each window's residual from a low-rank subspace estimated from reference windows, and subsequence-shape novelty. At each of four scales, FATES smooths and standardizes the witness responses, averages the two largest, and combines the scale scores using fixed weights. FATES requires neither per-series gradient optimization nor external pretraining. On the 180-series evaluation split of TSB-AD-M (17 source datasets), FATES achieves a five-seed mean VUS-PR of 0.4968, the highest among 25 methods. Paired per-series testing finds no statistically significant difference from training-based AxonAD. FATES's mean VUS-PR is 9.9\% higher than ExCal's (0.4520), the strongest training-free baseline. This margin is descriptive because ExCal has no per-series results. The reported result uses transductive batch calibration. Cross-fitted reference-only calibration yields a lower score.
\end{abstract}
\section{Introduction}

Multivariate time-series anomaly detection (TSAD) is used in industrial monitoring, vehicle telemetry, healthcare, and cloud infrastructure. Anomalies may involve changes in channel-wise variability, cross-channel dependencies, or local temporal patterns \cite{darban2024survey,liu2024tsbad}.

Most recent TSAD methods are learning-based. Reconstruction and prediction networks model normal temporal behavior, while attention-based and contrastive methods capture complex temporal dependencies \cite{audibert2020usad,su2019omnianomaly,xu2022anomalytransformer,yang2023dcdetector,wu2023timesnet}. These methods often require per-series optimization, substantial computational resources, or external pretraining, and may need retraining as operating conditions change \cite{kim2024newnormals}. Training-free detectors avoid per-series gradient optimization and external pretraining but still rely on representative reference data. On TSB-AD-M, classical detectors perform comparably to many neural methods but trail the strongest trained methods \cite{liu2024tsbad}.

Statistical detectors capture different aspects of anomalous behavior. Distribution based methods measure deviations in marginal statistics, PCA-based methods detect residuals outside low-dimensional subspaces, and Matrix Profile methods identify unusual subsequences \cite{li2020copod,li2023ecod,jackson1979pca,yeh2016mpi,zhu2016mpii,yeh2024mmpad}. Their scores differ in scale, distribution, and temporal response, complicating direct aggregation. Outlier ensembles normalize heterogeneous scores before applying a fixed aggregation rule \cite{kriegel2011interpreting,aggarwal2015theoretical}. In TSAD, FlowFuse learns score fusion with coupling flows, whereas ExCal combines expert maps without optimization \cite{qiu2026flowfuse,excal2026}. Combining complementary reference-based statistics without learned fusion weights remains less explored.

We propose FATES, a training-free method for multivariate TSAD that combines three reference-relative statistics, which we call witnesses. From a reference prefix, it computes channel-wise variance deviations, the squared residual norm after projecting each window onto a low-rank subspace, and local subsequence-shape novelty relative to a reference library. At four temporal scales, FATES smooths and standardizes the responses, averages the two largest at each scale, and combines the scale scores using fixed weights.

On TSB-AD-M (180 evaluation series from 17 source datasets) \cite{liu2024tsbad}, FATES achieves a five-seed mean VUS-PR of 0.4968, ranking first among 25 methods. A paired per-series comparison finds no statistically significant difference from AxonAD, the strongest training-based baseline. FATES's aggregate mean VUS-PR is 9.9\% higher than ExCal's (0.4520), the strongest training-free baseline, but this comparison is descriptive because per-series ExCal results are unavailable. The main result uses transductive batch calibration. We also evaluate cross-fitted reference-only calibration.

Our contributions are threefold:
\begin{itemize}
    \item The best-performing witness varies across series and source datasets. Removing any one reduces seed-0 VUS-PR by 0.022--0.026.

    \item We combine the witnesses through scale-wise standardization, Top-2 averaging, and fixed weights across four scales. Mean pooling, uniform scale weights, and global standardization each remain within 0.003 VUS-PR of the default.

    \item We evaluate FATES with nine metrics and analyze calibration strategies. Cross-fitting recovers 0.023 of the 0.031 VUS-PR loss associated with in-sample reference calibration.
\end{itemize}
\section{Related Work}
\label{sec:related}

\paragraph{Training-based TSAD methods.}
USAD and OmniAnomaly use reconstruction-based models \cite{audibert2020usad,su2019omnianomaly}, while Anomaly Transformer, TimesNet, and DCdetector capture temporal dependencies through attention-based association modeling, 2D temporal variation, and contrastive learning \cite{xu2022anomalytransformer,wu2023timesnet,yang2023dcdetector}. Recent work also explores frequency-domain representations and pretrained models for transferable or zero-shot detection \cite{ekambaram2026tspulse}. StreamVAE and AxonAD target anomaly detection in telemetry data \cite{ozer2026streamvae,ozer2027axonad}, while FlowFuse learns a joint distribution over the scores of four parallel detectors using coupling flows \cite{qiu2026flowfuse}. These methods rely on model training or external pretraining.

\paragraph{Training-free TSAD methods.}
Here, training-free means that a method requires neither per-series gradient optimization nor external pretraining. Statistical estimation and reference construction are still allowed. Classical methods include PCA residual detection, isolation forests, nearest-neighbor detectors, and distribution based methods such as COPOD and ECOD \cite{jackson1979pca,liu2008iforest,liu2012isolation,ramaswamy2000knn,breunig2000lof,li2020copod,li2023ecod}. Matrix Profile methods identify unusual subsequences through similarity-based comparisons \cite{yeh2016mpi,zhu2016mpii,yeh2024mmpad}. More recently, ExCal combines nearest-neighbor retrieval over raw states, a PCA subspace built from signal values and derivatives, and multi-scale robust statistics. It retains each expert map's excess above a training-percentile floor and applies prevalence- and rank-based aggregation over the complete scored series \cite{excal2026}. FATES uses three different reference-relative witnesses, measuring deviations in window-level channel variance, the squared residual norm of flattened windows after projection onto a low-rank subspace estimated from reference windows, and per-channel subsequence-shape novelty. It standardizes each witness independently at four temporal scales, averages the two largest responses at each scale, and combines the resulting scores using fixed scale weights. The main FATES setting also uses transductive batch calibration, with calibration moments estimated from all scored windows while reference statistics and structures remain prefix-based. Its aggregation does not use percentile floors or prevalence-based weighting.
\section{Task Definition}
\label{sec:task}

Let $X=[X^{\mathrm{ref}};X^{\mathrm{test}}]\in\mathbb{R}^{T\times d}$ denote a multivariate time series, where $X^{\mathrm{ref}}\in\mathbb{R}^{T_{\mathrm{ref}}\times d}$ is the designated reference prefix and $X^{\mathrm{test}}\in\mathbb{R}^{T_{\mathrm{test}}\times d}$ is the subsequent test region, with $T=T_{\mathrm{ref}}+T_{\mathrm{test}}$. The reference prefix serves as historical context but is not assumed to be anomaly-free. Given $X$ and $X^{\mathrm{ref}}$, the objective of TSAD is to construct a scoring function
\[
f:\mathbb{R}^{T\times d}\times\mathbb{R}^{T_{\mathrm{ref}}\times d}\rightarrow\mathbb{R}^{T},
\]
which produces an anomaly score sequence $\mathbf{s}=f(X;X^{\mathrm{ref}})=[s_1,\ldots,s_T]^\top$, where higher scores indicate stronger anomaly evidence. Following the official TSB-AD evaluation protocol, scores are returned over the complete series $X$, while $X^{\mathrm{test}}$ is the target region.

We consider two settings that differ in the data used to standardize witness responses. In both settings, reference statistics and structures are estimated from $X^{\mathrm{ref}}$ alone. In the \emph{transductive batch} setting, calibration moments (means and standard deviations) are estimated from all scored windows in $X$. In the \emph{reference-only} setting, they are estimated from $X^{\mathrm{ref}}$ alone. Neither setting is online, as smoothing and interpolation use observations on both sides of each time point. In the reference-only setting, the score at time $t$ looks approximately $160+m/2$ samples ahead, where $m$ denotes the shape length.
\section{Method}
\label{sec:method}

\begin{figure}[t]
\centering
\includegraphics[width=\linewidth]{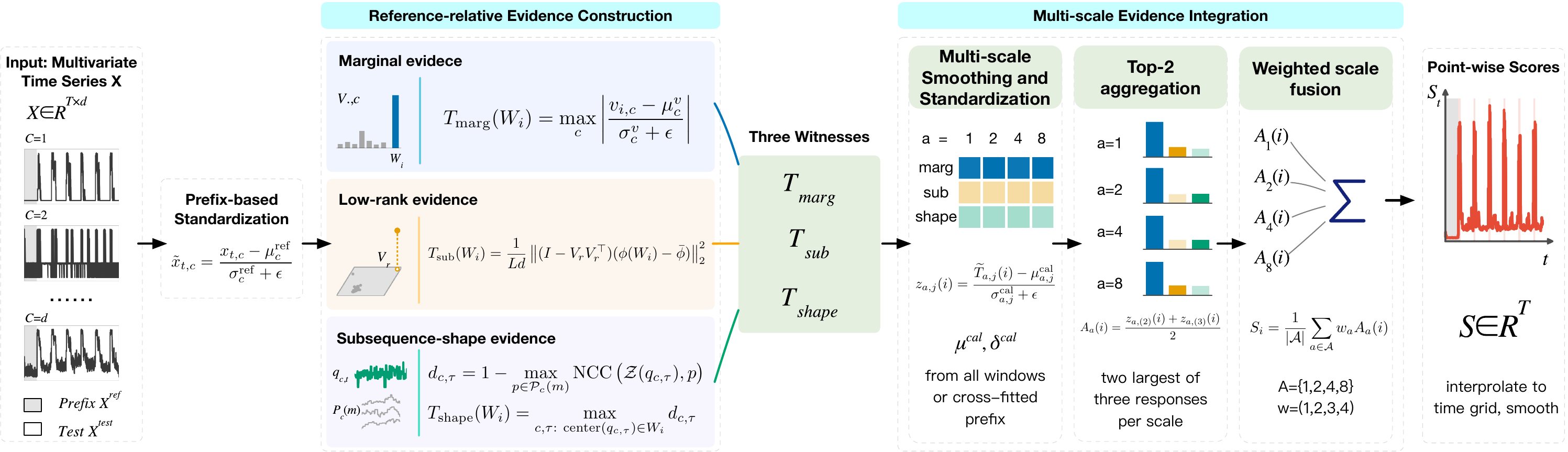}
\caption{Overview of FATES. (a) The witnesses compare windows with statistics from the reference prefix (gray). (b) They are smoothed at four scales, standardized per scale with the calibration set, fused by a Top-2 mean, and combined with fixed weights.}
\label{fig:framework}
\end{figure}

FATES combines three reference-relative statistical views of multivariate time series (Fig.~\ref{fig:framework}). The marginal witness measures channel-wise variability, the low-rank witness captures deviations from the joint structure of reference windows, and the shape witness detects unusual local subsequences. Their responses are standardized at multiple temporal scales and fused by averaging the two largest responses at each scale. Fixed weights then combine the scale-level scores to produce point-wise anomaly scores.

\subsection{Reference-relative Evidence Construction}

Let $X^{\mathrm{ref}}\in\mathbb{R}^{T_{\mathrm{ref}}\times d}$ denote the reference prefix. We standardize each channel using its reference mean $\mu_c^{\mathrm{ref}}$ and population standard deviation $\sigma_c^{\mathrm{ref}}$:
\begin{equation}
\tilde{x}_{t,c}
=
\frac{x_{t,c}-\mu_c^{\mathrm{ref}}}
{\sigma_c^{\mathrm{ref}}+\epsilon}.
\label{eq:normalization}
\end{equation}
The standardized values are clipped to $[-20,20]$ for numerical stability. We denote the resulting series by $\hat{X}$ and apply the same reference-derived transformation to both reference and test regions.

We extract overlapping windows $W_i\in\mathbb{R}^{L\times d}$ from $\hat{X}$ using length $L$ and stride $s_w$. Scoring windows cover the complete series, whereas reference windows are restricted to $X^{\mathrm{ref}}$. Let $\mathcal{I}_{\mathrm{ref}}$ denote the indices of windows entirely within the reference prefix, and let $N_{\mathrm{ref}}=|\mathcal{I}_{\mathrm{ref}}|$.

\paragraph{Marginal and low-rank evidence.}
Let $v_{i,c}$ denote the population variance of channel $c$ in window $W_i$. Its reference mean $\mu_c^v$ and population standard deviation $\sigma_c^v$ are computed across reference windows. For joint temporal--channel structure, let $\phi(W_i)\in\mathbb{R}^{Ld}$ denote the flattened window and $\bar{\phi}$ its mean over reference windows. We estimate an orthonormal basis $V_r\in\mathbb{R}^{Ld\times r}$ from the centered reference-window matrix using seeded randomized PCA. Its rank is
\begin{equation}
r=\max\left(1,\min\left(r_{\max},N_{\mathrm{ref}}-1,Ld\right)\right),
\label{eq:subspace_rank}
\end{equation}
The marginal and low-rank witnesses are defined as
\begin{equation}
\begin{aligned}
T_{\mathrm{marg}}(W_i)
&=\max_c\left|
\frac{v_{i,c}-\mu_c^v}{\sigma_c^v+\epsilon}
\right|,\\
T_{\mathrm{sub}}(W_i)
&=\frac{1}{Ld}
\left\|
(I-V_rV_r^\top)(\phi(W_i)-\bar{\phi})
\right\|_2^2.
\end{aligned}
\label{eq:statistical_witnesses}
\end{equation}
The marginal witness responds to both increases and decreases in channel variability. Taking the maximum across channels preserves deviations confined to individual channels. The low-rank witness measures the squared distance of a window from the affine subspace spanned by reference windows, capturing changes in their joint temporal--channel structure.

\paragraph{Subsequence-shape evidence.}
For channel $c$, let $q_{c,\tau}=\hat{x}_{\tau:\tau+m-1,c}$ denote a query subsequence and $\mathcal{P}_c(m)$ the library of z-normalized reference subsequences of length $m$. We determine $m$ from the dominant periods of strongly periodic channels in the reference prefix. The query novelty and the window-level witness are defined as
\begin{equation}
\begin{aligned}
d_{c,\tau}
&=1-\max_{p\in\mathcal{P}_c(m)}
\operatorname{NCC}\big(\mathcal{Z}(q_{c,\tau}),p\big),\\
T_{\mathrm{shape}}(W_i)
&=\max_{\substack{c,\tau:\\
\operatorname{center}(q_{c,\tau})\in W_i}}
d_{c,\tau},
\end{aligned}
\label{eq:shape_witness}
\end{equation}
where $\mathcal{Z}(\cdot)$ denotes z-normalization, $\operatorname{NCC}(a,b)=a^{\top}b/m$ is the zero-lag Pearson correlation between two z-normalized subsequences, and $\operatorname{center}(q_{c,\tau})=\tau+\lfloor m/2\rfloor$ (zero-based). Maximization over the reference library allows temporal alignment, while anti-correlated subsequences are not treated as matches. The witness is computed independently for each channel and max-pooled over channels and query positions. It therefore captures univariate subsequence novelty rather than joint multivariate shape changes.

Scoring queries cover the complete series at stride $q_{\mathrm{score}}$. Queries within the reference prefix can match themselves, yielding near-zero novelty. Zero-variance queries and constant channels are excluded. Windows without a query center inherit the response of the nearest query. Since $m$ can exceed $L$, a window's shape response may depend on observations outside that window, including observations across the reference--test boundary. 

\subsection{Multi-scale Evidence Integration}

The three witnesses produce responses with different scales and distributions. FATES smooths each response over neighboring windows and standardizes it independently at each temporal scale. Let $\mathcal{A}$ denote the set of temporal scales, with a centered moving average applied at each scale using edge padding. Let $\mathcal{J}=\{\mathrm{marg},\mathrm{sub},\mathrm{shape}\}$ denote the witness set, and let $\widetilde{T}_{a,j}(i)$ denote the smoothed response of witness $j$ at scale $a$ and window $i$. Its standardized response is
\begin{equation}
z_{a,j}(i)
=
\frac{\widetilde{T}_{a,j}(i)-\mu_{a,j}^{\mathrm{cal}}}
{\sigma_{a,j}^{\mathrm{cal}}+\epsilon},
\label{eq:calibration}
\end{equation}
where $\mu_{a,j}^{\mathrm{cal}}$ and $\sigma_{a,j}^{\mathrm{cal}}$ are the mean and standard deviation estimated over a calibration set $\mathcal{I}_{\mathrm{cal}}$. This set determines only the standardization. All reference statistics and structures are estimated from $\mathcal{I}_{\mathrm{ref}}$. In the transductive batch setting, $\mathcal{I}_{\mathrm{cal}}$ contains all scored windows. In the reference-only setting, it contains reference windows, whose responses are estimated out of sample through cross-fitting.

Cross-fitting addresses the degeneracy of in-sample low-rank residuals when the estimated subspace spans the centered reference windows. We divide the reference prefix into contiguous blocks and estimate the reference statistics and low-rank subspace without the block being evaluated. For the shape witness, reference subsequences overlapping the held-out block are excluded from the library. If no eligible reference subsequence remains, the corresponding novelty is set to zero.

FATES aggregates the standardized responses using a Top-$K$ mean with $K=2$. Let $z_{a,(1)}(i)\leq z_{a,(2)}(i)\leq z_{a,(3)}(i)$ denote the ordered responses of the three witnesses. The scale-level score and final window-level score are
\begin{equation}
\begin{aligned}
A_a(i)&=\frac{z_{a,(2)}(i)+z_{a,(3)}(i)}{2},\\
S_i&=\frac{1}{|\mathcal{A}|}\sum_{a\in\mathcal{A}}w_aA_a(i),
\end{aligned}
\label{eq:score_aggregation}
\end{equation}
where $w_a$ is the fixed weight assigned to scale $a$. This aggregation retains the two strongest responses at each scale while reducing the influence of a single dominant witness.

Finally, window-level scores are linearly interpolated from their window centers onto the original time grid. The interpolated scores are smoothed using a centered moving average, yielding the point-wise anomaly score sequence $\mathbf{s}\in\mathbb{R}^{T}$.
\section{Experiments}
\label{sec:experiments}

\subsection{Experimental Setup}
\label{sec:exp_setup}

We evaluate FATES on the 180-series evaluation split of TSB-AD-M, which covers 17 source datasets (Fig.~\ref{fig:main_results})~\cite{liu2024tsbad}. Performance is measured using nine metrics, including AUC-PR, AUC-ROC, VUS-PR, VUS-ROC, Standard-F1, PA-F1, Event-F1, Range-F1, and Affiliation-F~\cite{liu2024tsbad,excal2026}. We use VUS-PR as the primary metric because it evaluates range-based precision--recall performance across different buffer widths around anomaly boundaries~\cite{paparrizos2022vus,liu2024tsbad}. The five F1-type metrics follow the TSB-AD protocol and use label-optimal thresholds, so they represent upper-bound performance. PA-F1 is interpreted with caution given its known limitations~\cite{kim2022rigorous}.

We compare FATES with 24 baselines covering classical statistical and distance based detectors (IForest~\cite{liu2008iforest}, EIF~\cite{hariri2021extended}, HBOS~\cite{goldstein2012hbos}, COPOD~\cite{li2020copod}, LOF~\cite{breunig2000lof}, KNN~\cite{ramaswamy2000knn}, KMeansAD~\cite{yairi2001fault}, and RobustPCA~\cite{candes2011robust}), subsequence and calibration methods (Left STAMPi~\cite{yeh2016mpi} and ExCal~\cite{excal2026}), neural detectors (CNN~\cite{munir2019deepant}, LSTMAD~\cite{malhotra2015lstm}, Donut~\cite{xu2018donut}, USAD~\cite{audibert2020usad}, OmniAnomaly~\cite{su2019omnianomaly}, TranAD~\cite{tuli2022tranad}, and StreamVAE~\cite{ozer2026streamvae}), and temporal or representation based methods (PatchTST~\cite{nie2023patchtst}, TimesNet~\cite{wu2023timesnet}, Anomaly Transformer~\cite{xu2022anomalytransformer}, FITS~\cite{xu2024fits}, M2N2~\cite{kim2024newnormals}, PaAno+PAI~\cite{park2026paano}, and AxonAD~\cite{ozer2027axonad}). Table~\ref{tab:main} groups the baselines by optimization regime. Non-gradient methods are not necessarily parameter-free.

Aggregate baseline scores in Table~\ref{tab:main} are taken from the nine-metric TSB-AD-M rerun matrix released with ExCal, which evaluates all baselines using the current TSB-AD implementation and averages three seeds~\cite{excal2026}. FATES uses the same evaluation series, split, and evaluator. For per-series analyses (Table~\ref{tab:significance} and Fig.~\ref{fig:main_results}), we use the publicly available TSB-AD results~\cite{liu2024tsbad}. These are separate runs and do not always agree with the rerun aggregates. The AxonAD means differ by 0.0034 (0.4954 versus 0.4920), while the differences for TimesNet, FITS, TranAD, and USAD range from 0.10 to 0.21. The cause of the larger discrepancies is unclear. Accordingly, Table~\ref{tab:main} reports rerun aggregates, whereas Fig.~\ref{fig:main_results} and the paired analysis use the public per-series results.

FATES is deterministic apart from the randomized low-rank basis. Unless stated otherwise, experiments use seed 0. The five-seed mean VUS-PR is 0.4968, with a standard deviation of approximately 0.0005. Variants involving the low-rank witness also remain within 0.001 of their seed-0 results. The reported configuration uses $L=64$, $s_w=32$, $r_{\max}=100$, $\mathcal{A}=\{1,2,4,8\}$, $w=(1,2,3,4)$, $K=2$, and $h=8$. These settings were explored on the evaluation series during method development and subsequently fixed. The evaluation split is therefore not an untouched test set. As a retrospective check, the scale set, scale weights, and $K$ also rank highest in a grid of 28 configurations on the official TSB-AD-M tuning split (20 series), although three series overlap with the evaluation split. This result is not independent validation. Experiments run in Python 3.10.12 on a Linux server with an Intel Xeon CPU. A V100 GPU is used only for FFT-based NCC computation. On an Apple M3 CPU with four threads, FATES scores a series in a median of 4\,s, with a maximum of 6.6\,min and peak memory below 1.9\,GB. The shape witness accounts for over 99\% of the runtime.

\subsection{Results}
\label{sec:main_results}

Table~\ref{tab:main} shows that FATES achieves the highest VUS-PR (0.4970), AUC-PR (0.4637), and Range-F1 (0.5062) among the 25 methods. It ranks second in AUC-ROC, VUS-ROC, and Standard-F1, and third in Affiliation-F. Its lower ranks in Event-F1 and PA-F1 (eighth and twelfth, respectively) reflect a different aspect of its detection behavior. As examined in Sec.~\ref{sec:hyperparameter}, adding coarser temporal scales improves range coverage at the expense of point- and event-level detection. Overall, FATES performs particularly well on ranking-based and range-oriented metrics, although its advantage does not extend uniformly across all evaluation criteria.

\begin{table}[t]
\centering
\caption{Performance comparison on TSB-AD-M (180 evaluation series). Baselines are grouped by optimization regime and sorted by VUS-PR within each group. VUS-PR is highlighted as the primary metric. Best and second-best results are shown in bold and underlined, respectively. Baseline results are per-series means from the nine-metric TSB-AD-M rerun matrix of ExCal (three seeds)~\cite{excal2026}. Under the TSB-AD protocol, the gradient-trained baselines and Left STAMPi are fit on the prefix and the other classical baselines on the whole series; ExCal is transductive. FATES reports seed 0 in the transductive batch setting; its five-seed mean VUS-PR is 0.4968.}
\label{tab:main}
\scriptsize
\setlength{\tabcolsep}{2pt}
\renewcommand{\arraystretch}{1.06}
\resizebox{\linewidth}{!}{%
\begin{tabular}{@{}l>{\columncolor{gray!10}}c*{8}{c}@{}}
\toprule
& \multicolumn{1}{c}{\cellcolor{gray!10}\textit{Primary metric}} & \multicolumn{8}{c}{\textit{Complementary metrics}} \\
\cmidrule(lr){2-2}
\cmidrule(lr){3-10}
Method & \textbf{VUS-PR} & AUC-PR & AUC-ROC & VUS-ROC & Std-F1 & PA-F1 & Event-F1 & Range-F1 & Aff-F \\
\midrule
\multicolumn{10}{@{}l}{\textit{Gradient-trained baselines}} \\
\addlinespace[2pt]
AxonAD & \underline{0.4920} & \underline{0.4510} & \textbf{0.8280} & \textbf{0.8540} & \textbf{0.5340} & 0.7090 & \underline{0.6150} & \underline{0.4830} & 0.8620 \\
StreamVAE & 0.4240 & 0.3830 & 0.7550 & 0.7710 & 0.4510 & 0.5330 & 0.4690 & 0.4170 & 0.8300 \\
PaAno+PAI & 0.4040 & 0.3980 & 0.7840 & 0.8060 & 0.4330 & 0.7730 & 0.6120 & 0.3760 & \textbf{0.8700} \\
USAD & 0.4030 & 0.3630 & 0.7370 & 0.7650 & 0.4330 & 0.6230 & 0.5190 & 0.4230 & 0.8370 \\
TimesNet & 0.3920 & 0.3400 & 0.6710 & 0.7110 & 0.4130 & 0.6720 & 0.5370 & 0.4080 & 0.8490 \\
PatchTST & 0.3900 & 0.3350 & 0.6750 & 0.7170 & 0.4060 & 0.7080 & 0.5370 & 0.3780 & 0.8460 \\
FITS & 0.3600 & 0.3020 & 0.6590 & 0.7090 & 0.3690 & 0.7210 & 0.5250 & 0.2800 & 0.8490 \\
CNN & 0.3530 & 0.3510 & 0.7740 & 0.8070 & 0.4130 & \underline{0.8260} & \textbf{0.6450} & 0.3020 & \underline{0.8670} \\
M2N2 & 0.3220 & 0.3210 & 0.7410 & 0.7760 & 0.3810 & \textbf{0.8740} & 0.6010 & 0.2820 & 0.8580 \\
TranAD & 0.3170 & 0.3190 & 0.7100 & 0.7450 & 0.3840 & 0.7890 & 0.6080 & 0.2840 & 0.8470 \\
OmniAnomaly & 0.3160 & 0.3150 & 0.7060 & 0.7440 & 0.3750 & 0.7870 & 0.6040 & 0.2940 & 0.8490 \\
Donut & 0.2540 & 0.2150 & 0.6210 & 0.6800 & 0.2810 & 0.5270 & 0.4000 & 0.1780 & 0.7670 \\
LSTMAD & 0.2430 & 0.2470 & 0.5980 & 0.6230 & 0.2970 & 0.6630 & 0.5070 & 0.2010 & 0.7020 \\
Anomaly Transformer & 0.1170 & 0.0740 & 0.5050 & 0.5370 & 0.1180 & 0.6510 & 0.3960 & 0.1520 & 0.7540 \\
\midrule
\multicolumn{10}{@{}l}{\textit{Non-gradient baselines}} \\
\addlinespace[2pt]
ExCal & 0.4520 & 0.4210 & 0.7720 & 0.7940 & 0.4660 & 0.6350 & 0.5580 & 0.4410 & 0.8560 \\
Left STAMPi & 0.3210 & 0.2530 & 0.7000 & 0.7350 & 0.3110 & 0.5970 & 0.4390 & 0.3020 & 0.8090 \\
KMeansAD & 0.2870 & 0.2490 & 0.6870 & 0.7240 & 0.3050 & 0.6720 & 0.4840 & 0.3270 & 0.8220 \\
IForest & 0.2490 & 0.2110 & 0.7040 & 0.7440 & 0.2810 & 0.6560 & 0.4030 & 0.2440 & 0.8010 \\
RobustPCA & 0.2370 & 0.2390 & 0.5900 & 0.6120 & 0.2830 & 0.5710 & 0.3790 & 0.3300 & 0.7900 \\
EIF & 0.2060 & 0.1860 & 0.6690 & 0.7060 & 0.2580 & 0.7390 & 0.4310 & 0.2570 & 0.8100 \\
COPOD & 0.2020 & 0.2050 & 0.6520 & 0.6820 & 0.2690 & 0.7170 & 0.4140 & 0.2420 & 0.7990 \\
HBOS & 0.1860 & 0.1610 & 0.6330 & 0.6690 & 0.2440 & 0.6670 & 0.3990 & 0.2440 & 0.7960 \\
KNN & 0.1700 & 0.1330 & 0.4990 & 0.5720 & 0.1840 & 0.6810 & 0.4470 & 0.2050 & 0.7910 \\
LOF & 0.1320 & 0.0960 & 0.5340 & 0.5900 & 0.1510 & 0.5630 & 0.3250 & 0.1490 & 0.7640 \\
\midrule
\textbf{FATES (Ours)} & \textbf{0.4970} & \textbf{0.4637} & \underline{0.7976} & \underline{0.8080} & \underline{0.5076} & 0.6727 & 0.5574 & \textbf{0.5062} & 0.8633 \\
\bottomrule
\end{tabular}%
}
\end{table}

\begin{figure}[t]
\centering
\includegraphics[width=\linewidth]{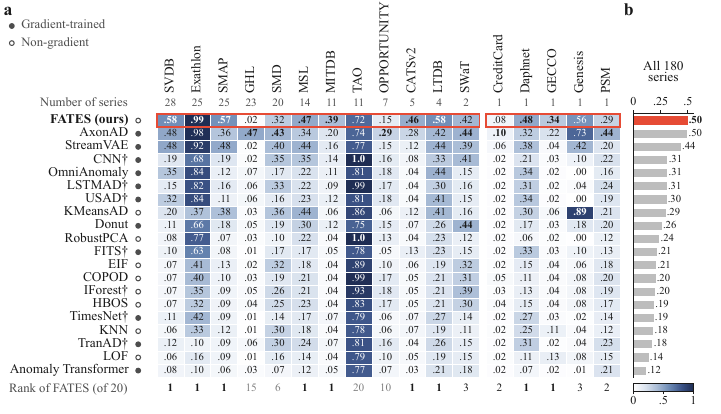}
\caption{Per-source results on TSB-AD-M. \textbf{a}, Mean VUS-PR on each source dataset for FATES and the 19 baselines of Table~\ref{tab:main} with public per-series results~\cite{liu2024tsbad}; bold marks the best method per source, and the bottom row gives the rank of FATES. \textbf{b}, Mean over all 180 series, by which rows are sorted. Values are the public per-series results rather than the rerun aggregates of Table~\ref{tab:main}; $\dagger$: the two differ by more than 0.02.}
\label{fig:main_results}
\end{figure}

Figure~\ref{fig:main_results} provides a source-level view using the 19 baselines with public per-series results. Among the 20 methods, FATES ranks first on 9 of the 17 sources and among the top three on 13. Two of the first-place results, Daphnet and GECCO, are based on a single series. Performance varies considerably across sources. FATES ranks 15th on GHL, with a VUS-PR of 0.02, and last on TAO, although all methods exceed 0.7 on the latter. On both sources, the individual witnesses are also weak, indicating that these cases are not caused by the aggregation rule alone. The current statistical views and shared windowing procedure may not adequately capture the anomalous patterns in these datasets. These results show that the gains from combining the witnesses depend on the source characteristics.

Table~\ref{tab:significance} compares FATES and AxonAD using paired per-series results. FATES obtains a mean VUS-PR of 0.4970, compared with 0.4954 for AxonAD, with a mean difference of 0.0016. The two-sided Wilcoxon signed-rank test gives $p=1.000$, and the 95\% paired bootstrap interval is [$-0.0419$, $0.0462$]. Resampling source datasets before individual series produces a wider interval of [$-0.153$, $0.129$], reflecting substantial variation across sources. Thus, although FATES ranks first in the aggregate comparison, the paired results do not establish a statistically significant advantage over AxonAD.

A test-region-only evaluation gives FATES a VUS-PR of 0.5004 and an AUC-PR of 0.4650, compared with 0.4968 and 0.4636 over the complete series in the same CPU rerun. The prefix therefore does not inflate the reported scores. Among the 20 series with contaminated prefixes, FATES obtains a higher mean VUS-PR than AxonAD (0.615 versus 0.580), but wins on only 6 series. This difference between mean performance and per-series wins further illustrates the heterogeneity of the benchmark. ExCal has no available per-series results, so its 9.9\% aggregate margin over FATES is descriptive. This comparison also involves FATES's five-seed mean and ExCal's three-seed rerun.

\begin{table}[t]
\centering
\caption{Paired per-series VUS-PR comparison of FATES (seed 0) and AxonAD on the 180 evaluation series, with a two-sided Wilcoxon signed-rank test and a 95\% percentile interval from 10{,}000 paired bootstrap resamples of series.}
\label{tab:significance}
\scriptsize
\setlength{\tabcolsep}{3pt}
\resizebox{\linewidth}{!}{%
\begin{tabular}{@{}lrrrrrr@{}}
\toprule
Comparison & $n$ & FATES & Baseline & Mean $\Delta$ [95\% CI] & Wins/losses & $p$ \\
\midrule
FATES vs.\ AxonAD & 180 & 0.4970 & 0.4954 & +0.0016 [$-$0.0419, 0.0462] & 94/86 & 1.000 \\
\bottomrule
\end{tabular}}
\end{table}

\subsection{Ablation Study}
\label{sec:ablation}

Table~\ref{tab:ablation} examines the contribution of each witness. Removing the marginal, low-rank, or shape witness reduces VUS-PR from 0.4970 to 0.4723, 0.4753, or 0.4707, respectively. The corresponding decreases are 0.0247, 0.0217, and 0.0263. All three reductions are supported by paired bootstrap intervals over individual series, although the intervals include zero when source datasets are resampled first. The mean also decreases on 10 or 11 of the 17 sources. These results indicate that the three witnesses contribute complementary information, while the variation across sources limits the strength of a benchmark-wide claim.

Among the individual witnesses, the marginal variant achieves the highest VUS-PR (0.4635), followed by the low-rank and shape variants (0.4311 and 0.3610). The marginal-only variant is competitive with the external baselines, although this comparison also reflects FATES's shared smoothing and standardization pipeline. Combining two witnesses improves over individual variants, but none of the two-witness combinations matches the full model. The full combination therefore benefits from retaining all three statistical views.

The contribution of each witness also varies across series. Excluding GHL, where all three witnesses perform poorly, the low-rank witness performs best on 70 of 157 series, compared with 47 for the marginal witness and 40 for the shape witness. This preference is source-dependent. For example, the low-rank witness performs best on 23 of the 25 Exathlon series. At the window level, the shape responses have relatively low rank correlations with the marginal and low-rank responses, with median Spearman correlations of 0.14 and 0.21, respectively. The marginal and low-rank responses are more strongly correlated (0.48). This pattern helps explain why the shape witness, despite being the weakest individual component, contributes to the fused score. The results support complementarity but do not imply that the witnesses are statistically independent or correspond to distinct anomaly classes.

\begin{figure}[tb]
\centering
\includegraphics[width=\linewidth]{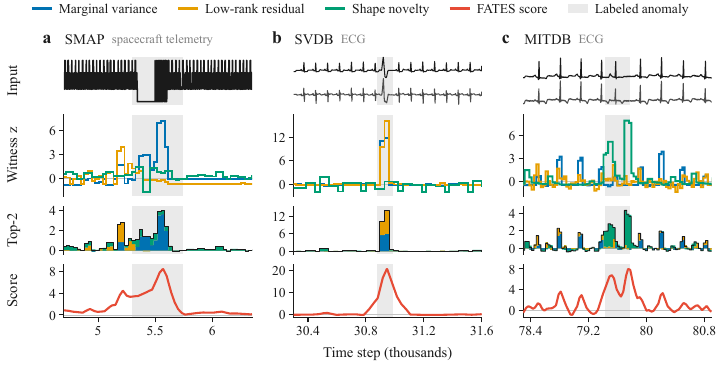}
\caption{Witness responses and FATES scores on three series selected by a fixed rule (Sec.~\ref{sec:ablation}; TSB-AD-M files 160, 108, and 031; all crops lie in the test region). Rows: input (\textbf{a}, the telemetry channel; \textbf{b} and \textbf{c}, both leads); standardized witness responses at scale~1; the scale-1 Top-2 mean $A_1$, filled by the contributions of the two selected witnesses; the final score.}
\label{fig:witness_cases}
\end{figure}

Figure~\ref{fig:witness_cases} illustrates how different witnesses respond to different series. For each witness, we select the series in which its response most exceeds those of the other two, subject to an overall FATES VUS-PR of at least 0.5 and the absence of a prefix-constant channel that changes later. In (a), a telemetry channel departs from its regular oscillation during the labeled interval, producing a strong marginal response. The low-rank witness also responds approximately 100 steps before the anomaly onset. In (b), an abnormal heartbeat primarily activates the low-rank witness, accompanied by a marginal response. In (c), an abnormal ECG segment produces the strongest response from the shape witness. In these selected cases, the dominant witness is among the Top-2 responses in 88\%, 87\%, and 94\% of anomalous windows at scale 1, respectively. The second selected witness varies over time, illustrating the role of Top-2 aggregation in combining evidence from different sources.

\begin{table}[tb]
\centering
\caption{Component ablation on TSB-AD-M (180 evaluation series, seed 0). Marg., LR, and Shape denote the marginal variance, low-rank subspace, and subsequence-shape witnesses, respectively. Single- and two-witness variants average the active standardized responses at each scale; FATES averages the two largest responses (Top-2 mean). VUS-PR is the primary metric.}
\label{tab:ablation}
\scriptsize
\setlength{\tabcolsep}{2pt}
\renewcommand{\arraystretch}{1.05}
\resizebox{\linewidth}{!}{%
\begin{tabular}{@{}l>{\columncolor{gray!10}}c*{8}{c}@{}}
\toprule
& \multicolumn{1}{c}{\cellcolor{gray!10}\textit{Primary metric}} & \multicolumn{8}{c}{\textit{Complementary metrics}} \\
\cmidrule(lr){2-2}
\cmidrule(lr){3-10}
Witness set & \textbf{VUS-PR} & AUC-PR & AUC-ROC & VUS-ROC & Std-F1 & PA-F1 & Event-F1 & Range-F1 & Aff-F \\
\midrule
\multicolumn{10}{@{}l}{\textit{Single-witness}} \\
Marg. & 0.4635 & 0.4262 & 0.7473 & 0.7686 & 0.4726 & 0.5882 & 0.4967 & 0.4186 & 0.8217 \\
LR & 0.4311 & 0.4068 & 0.7627 & 0.7721 & 0.4505 & 0.6001 & 0.4907 & 0.4450 & 0.8478 \\
Shape & 0.3610 & 0.3175 & 0.7294 & 0.7461 & 0.3744 & 0.5820 & 0.4240 & 0.3814 & 0.8318 \\
\midrule
\multicolumn{10}{@{}l}{\textit{Two-witness}} \\
Marg. + LR & 0.4707 & 0.4424 & 0.7675 & 0.7789 & 0.4897 & 0.6364 & 0.5376 & 0.4911 & 0.8518 \\
Marg. + Shape & 0.4753 & 0.4358 & 0.7635 & 0.7828 & 0.4781 & 0.6716 & 0.5483 & 0.4828 & 0.8573 \\
LR + Shape & 0.4723 & 0.4454 & 0.7951 & 0.8050 & 0.4853 & 0.6632 & 0.5295 & 0.4864 & 0.8630 \\
\midrule
\textbf{FATES (Ours)} & \textbf{0.4970} & \textbf{0.4637} & \textbf{0.7976} & \textbf{0.8080} & \textbf{0.5076} & \textbf{0.6727} & \textbf{0.5574} & \textbf{0.5062} & \textbf{0.8633} \\
\bottomrule
\end{tabular}%
}
\end{table}

\subsection{Sensitivity Analysis}
\label{sec:hyperparameter}

Each sensitivity experiment varies one design choice. We report paired 95\% bootstrap intervals over the 180 series. These analyses are exploratory and are not adjusted for multiple comparisons. Where relevant, we also examine intervals obtained by resampling source datasets before individual series.

\begin{table}[p]
\centering
\caption{Sensitivity to witness aggregation, scale configuration, and calibration on TSB-AD-M (180 evaluation series, seed 0). VUS-PR is highlighted as the primary metric; the remaining columns follow Table~\ref{tab:main}. FATES marks the default. Bold and italics mark the best and second-best values within the aggregation and weight groups. Retained scales keep their default weights; Global reuses the scale-1 moments of each witness at all scales; A0, A1, A2, and A3 calibrate on all scored, in-sample prefix, cross-fitted prefix, and test-region windows, respectively; rows marked $^{*}$ come from the CPU rerun of Sec.~\ref{sec:hyperparameter}, so A2 is compared with the A0 row of that run.}
\label{tab:sensitivity}
\scriptsize
\setlength{\tabcolsep}{2pt}
\renewcommand{\arraystretch}{1.03}
\resizebox{\linewidth}{!}{%
\begin{tabular}{@{}l>{\columncolor{gray!10}}c*{8}{c}@{}}
\toprule
& \multicolumn{1}{c}{\cellcolor{gray!10}\textit{Primary metric}} & \multicolumn{8}{c}{\textit{Complementary metrics}} \\
\cmidrule(lr){2-2}
\cmidrule(lr){3-10}
Setting & \textbf{VUS-PR} & AUC-PR & AUC-ROC & VUS-ROC & Std-F1 & PA-F1 & Event-F1 & Range-F1 & Aff-F \\
\midrule
\multicolumn{10}{@{}l}{\textit{Witness aggregation}} \\
Max & 0.4874 & 0.4536 & \textbf{0.7982} & \textbf{0.8087} & \textit{0.5062} & \textbf{0.6890} & \textbf{0.5605} & 0.4933 & 0.8601 \\
Top-2 mean (FATES) & \textbf{0.4970} & \textbf{0.4637} & \textit{0.7976} & \textit{0.8080} & \textbf{0.5076} & \textit{0.6727} & \textit{0.5574} & \textit{0.5062} & \textit{0.8633} \\
3-response mean & \textit{0.4946} & \textit{0.4610} & 0.7944 & 0.8054 & 0.5028 & 0.6718 & 0.5545 & \textbf{0.5097} & \textbf{0.8654} \\
\midrule
\multicolumn{10}{@{}l}{\textit{Scale weights}} \\
Uniform $(1,1,1,1)$ & \textbf{0.4984} & \textbf{0.4649} & \textit{0.7974} & \textbf{0.8107} & \textbf{0.5077} & \textbf{0.6912} & \textbf{0.5662} & \textit{0.5023} & \textbf{0.8652} \\
Increasing $(1,2,3,4)$ (FATES) & \textit{0.4970} & \textit{0.4637} & \textbf{0.7976} & \textit{0.8080} & \textit{0.5076} & \textit{0.6727} & \textit{0.5574} & \textbf{0.5062} & \textit{0.8633} \\
\midrule
\multicolumn{10}{@{}l}{\textit{Temporal-scale set}} \\
$\{1\}$ & 0.4848 & 0.4522 & 0.7896 & 0.8107 & 0.4946 & 0.7192 & 0.5854 & 0.4725 & 0.8668 \\
$\{2\}$ & 0.4815 & 0.4414 & 0.7895 & 0.8097 & 0.4867 & 0.7076 & 0.5675 & 0.4704 & 0.8656 \\
$\{4\}$ & 0.4899 & 0.4540 & 0.7943 & 0.8064 & 0.5045 & 0.6766 & 0.5556 & 0.4963 & 0.8640 \\
$\{8\}$ & 0.4492 & 0.4020 & 0.7889 & 0.7942 & 0.4819 & 0.5971 & 0.4966 & 0.4642 & 0.8570 \\
$\{1,2\}$ & 0.4867 & 0.4493 & 0.7910 & 0.8106 & 0.4928 & 0.7123 & 0.5762 & 0.4747 & 0.8654 \\
$\{1,2,4\}$ & 0.4938 & 0.4583 & 0.7949 & 0.8103 & 0.5025 & 0.6980 & 0.5696 & 0.4937 & 0.8656 \\
$\{1,2,4,8\}$ (FATES) & 0.4970 & 0.4637 & 0.7976 & 0.8080 & 0.5076 & 0.6727 & 0.5574 & 0.5062 & 0.8633 \\
$\{1,2,4,8,16\}$ & 0.4898 & 0.4597 & 0.7989 & 0.8043 & 0.5041 & 0.6469 & 0.5434 & 0.5087 & 0.8628 \\
$\{2,4,8\}$ & 0.4931 & 0.4574 & 0.7968 & 0.8063 & 0.5042 & 0.6631 & 0.5488 & 0.5012 & 0.8624 \\
$\{1,4,8\}$ & 0.4963 & 0.4633 & 0.7974 & 0.8054 & 0.5104 & 0.6588 & 0.5498 & 0.5065 & 0.8625 \\
$\{1,2,8\}$ & 0.4962 & 0.4627 & 0.7974 & 0.8079 & 0.5050 & 0.6709 & 0.5544 & 0.4997 & 0.8624 \\
\midrule
\multicolumn{10}{@{}l}{\textit{Score standardization}} \\
None & 0.4833 & 0.4425 & 0.7667 & 0.7876 & 0.4853 & 0.6026 & 0.5085 & 0.4280 & 0.8281 \\
Global & 0.4992 & 0.4671 & 0.7990 & 0.8099 & 0.5094 & 0.6855 & 0.5655 & 0.5081 & 0.8667 \\
Scale-wise (FATES) & 0.4970 & 0.4637 & 0.7976 & 0.8080 & 0.5076 & 0.6727 & 0.5574 & 0.5062 & 0.8633 \\
\midrule
\multicolumn{10}{@{}l}{\textit{Calibration domain}} \\
Full series (A0, FATES) & 0.4970 & 0.4637 & 0.7976 & 0.8080 & 0.5076 & 0.6727 & 0.5574 & 0.5062 & 0.8633 \\
Reference prefix (A1) & 0.4660 & 0.4334 & 0.7780 & 0.7889 & 0.4783 & 0.6193 & 0.5137 & 0.4523 & 0.8466 \\
Test region (A3) & 0.4818 & 0.4503 & 0.7964 & 0.8070 & 0.4942 & 0.6604 & 0.5413 & 0.4829 & 0.8564 \\
Full series (A0)$^{*}$ & 0.4968 & 0.4636 & 0.7956 & 0.8058 & 0.5068 & 0.6627 & 0.5539 & 0.5051 & 0.8615 \\
Cross-fitted prefix (A2)$^{*}$ & 0.4887 & 0.4512 & 0.7998 & 0.8150 & 0.4949 & 0.6698 & 0.5403 & 0.4903 & 0.8609 \\
\bottomrule
\end{tabular}%
}

\vspace{3mm}
\caption{Sensitivity to structural parameters on TSB-AD-M (180 evaluation series, seed 0). VUS-PR is highlighted as the primary metric; the remaining columns follow Table~\ref{tab:main}. FATES marks the default.}
\label{tab:sensitivity_params}
\scriptsize
\setlength{\tabcolsep}{2pt}
\renewcommand{\arraystretch}{1.04}
\resizebox{\linewidth}{!}{%
\begin{tabular}{@{}l>{\columncolor{gray!10}}c*{8}{c}@{}}
\toprule
& \multicolumn{1}{c}{\cellcolor{gray!10}\textit{Primary metric}} & \multicolumn{8}{c}{\textit{Complementary metrics}} \\
\cmidrule(lr){2-2}
\cmidrule(lr){3-10}
Parameter setting & \textbf{VUS-PR} & AUC-PR & AUC-ROC & VUS-ROC & Std-F1 & PA-F1 & Event-F1 & Range-F1 & Aff-F \\
\midrule
\multicolumn{10}{@{}l}{\textit{Shape length}} \\
Period-adaptive $m$ (FATES) & 0.4970 & 0.4637 & 0.7976 & 0.8080 & 0.5076 & 0.6727 & 0.5574 & 0.5062 & 0.8633 \\
Fixed $m=16$ & 0.4644 & 0.4397 & 0.7735 & 0.7878 & 0.4849 & 0.6480 & 0.5412 & 0.4873 & 0.8501 \\
Fixed $m=32$ & 0.4680 & 0.4402 & 0.7779 & 0.7918 & 0.4853 & 0.6586 & 0.5343 & 0.4880 & 0.8513 \\
Fixed $m=64$ & 0.4794 & 0.4493 & 0.7871 & 0.7999 & 0.4936 & 0.6609 & 0.5424 & 0.4913 & 0.8554 \\
Fixed $m=128$ & 0.4964 & 0.4640 & 0.7945 & 0.8042 & 0.5050 & 0.6664 & 0.5548 & 0.5048 & 0.8626 \\
\midrule
\multicolumn{10}{@{}l}{\textit{Window length}} \\
$L=32$ & 0.5017 & 0.4696 & 0.7914 & 0.8088 & 0.5071 & 0.7091 & 0.5880 & 0.4893 & 0.8671 \\
$L=64$ (FATES) & 0.4970 & 0.4637 & 0.7976 & 0.8080 & 0.5076 & 0.6727 & 0.5574 & 0.5062 & 0.8633 \\
$L=128$ & 0.4809 & 0.4484 & 0.7945 & 0.7963 & 0.4976 & 0.6210 & 0.5238 & 0.4881 & 0.8564 \\
\midrule
\multicolumn{10}{@{}l}{\textit{Window stride}} \\
$s_w=16$ & 0.4964 & 0.4625 & 0.7912 & 0.8076 & 0.5041 & 0.6948 & 0.5715 & 0.4887 & 0.8667 \\
$s_w=32$ (FATES) & 0.4970 & 0.4637 & 0.7976 & 0.8080 & 0.5076 & 0.6727 & 0.5574 & 0.5062 & 0.8633 \\
\midrule
\multicolumn{10}{@{}l}{\textit{Subspace rank cap}} \\
$r_{\max}=50$ & 0.5004 & 0.4682 & 0.7958 & 0.8062 & 0.5103 & 0.6769 & 0.5633 & 0.5092 & 0.8625 \\
$r_{\max}=100$ (FATES) & 0.4970 & 0.4637 & 0.7976 & 0.8080 & 0.5076 & 0.6727 & 0.5574 & 0.5062 & 0.8633 \\
$r_{\max}=200$ & 0.5076 & 0.4743 & 0.8005 & 0.8111 & 0.5153 & 0.6767 & 0.5692 & 0.5108 & 0.8683 \\
\bottomrule
\end{tabular}%
}
\end{table}

The aggregation results show that retaining multiple witness responses is more important than selecting a particular pooling rule. Replacing Top-2 averaging with the maximum reduces VUS-PR by 0.0097 over five seeds, although the source-level interval includes zero. Averaging all three responses produces a smaller and statistically indistinguishable change of $-0.0025$. Uniform scale weights and global standardization also yield similar results, with VUS-PR increases of 0.0014 and 0.0022, respectively. In contrast, removing standardization reduces VUS-PR by 0.014, AUC-ROC by 0.031, and Range-F1 by 0.078. The results therefore support standardizing the witness responses before aggregation, while the precise pooling rule and scale weights have a smaller effect.

Using four temporal scales also improves VUS-PR over any single scale. The best single-scale setting, $\{4\}$, scores 0.4899, which is 0.0072 below the four-scale configuration. Removing scales 2, 4, or 8 changes VUS-PR by at most 0.0032, whereas removing scale 1 reduces it by 0.0040. The metric changes also reveal a trade-off between temporal coverage and localization. Expanding from scale $\{1\}$ to $\{1,2,4,8\}$ reduces PA-F1 from 0.719 to 0.673 and Event-F1 from 0.585 to 0.557, while increasing Range-F1 from 0.473 to 0.506. Coarser scales thus improve the detection of extended anomalous intervals but may weaken point- and event-level localization. This explains the metric profile observed in Table~\ref{tab:main}.

Calibration has a larger effect when the reference prefix is used for both fitting and calibration. The VUS-PR decreases from 0.4970 with full-series calibration (A0) to 0.4660 with in-sample prefix calibration (A1). This decrease is largely associated with degeneracy in the low-rank witness. In 86 series satisfying $N_{\mathrm{ref}}-1\leq r_{\max}$, the in-sample subspace residual is zero for every reference window. These series account for over 80\% of the observed decrease.

Cross-fitting alleviates this problem. In a separate CPU-only rerun, full-series calibration gives 0.4968, while cross-fitted prefix calibration gives 0.4887. The corresponding decrease is 0.0082, compared with 0.0313 for in-sample prefix calibration in the same rerun. Cross-fitting therefore recovers 0.0231 VUS-PR, although the source-level interval includes zero. For the low-rank witness alone, cross-fitting changes VUS-PR by only 0.0019 relative to full-series calibration. The remaining difference between the full model and full-series calibration is not statistically significant at the series level, but the interval still allows a decrease of 0.026. Cross-fitting substantially narrows the calibration gap without establishing equivalence. Its reference responses are estimated using models fitted on four fifths of the prefix. Calibration on the test region alone gives a VUS-PR of 0.4818.

The structural parameter analysis shows different levels of sensitivity across components. The period-adaptive shape length performs similarly to a fixed length of 128 (0.4964), and both outperform fixed lengths of 64 or less. Changes in window length, stride, and rank caps of 50 produce differences that are not statistically significant under the reported series-level intervals. The most notable result is obtained with $r_{\max}=200$, which raises VUS-PR from 0.4970 to 0.5076. The increase is 0.0105, with a 95\% CI of [0.004, 0.019], and remains positive under source-level resampling [0.001, 0.026]. The higher score occurs on 15 of the 17 sources, with approximately 95\% of the gain coming from the 94 series in which the rank cap is active. This suggests that the default rank cap of 100 can limit the subspace representation for longer reference sequences. Since the low-rank witness accounts for less than 1\% of runtime, a larger cap is computationally feasible. We retain the reported configuration rather than reselecting parameters on the same evaluation split. Independent evaluation of the larger rank cap remains an important next step.


\section{Conclusion}
\label{sec:conclusion}

We presented FATES, a training-free TSAD method that combines three references relative witnesses through multi-scale standardization and fixed Top-2 aggregation. On TSB-AD-M, FATES achieves the highest mean VUS-PR among 25 methods (0.4968 over five seeds). Its paired difference from AxonAD is not significant, while its 9.9\% margin over ExCal is descriptive. Ablations support the complementary roles of the three witnesses, and cross-fitting recovers most of the performance loss under reference-only calibration.

\paragraph{Limitations.} Evaluation is limited to one benchmark whose series were used during method development, making independent validation necessary. FATES is an offline detector, and its F1 metrics use label-optimal thresholds. A label-free alarm rule remains to be developed. Anomalies in the reference prefix can affect the reference statistics, while channels constant in the prefix can produce large responses when they change. The poor GHL result (VUS-PR 0.02) may reflect limited sensitivity to sustained level shifts. The shape witness also dominates runtime on long series. Incorporating level-sensitive evidence and improving shape-matching efficiency are natural directions for future work.

\bibliographystyle{splncs04}
\bibliography{mybib}

\end{document}